%% file: main.tex
\documentclass{article}
\usepackage[tikz]{KLMM/klmm}
\input{app/table_difficulty}
\newcommand{\bench}{\textsc{LeanNTBench}}
\newcommand{\code}[1]{\texttt{#1}}
\title{LeanNTBench: A Lean 4 Benchmark of Textbook and Monograph Number Theory}
\author{Dakai Guo\institution{State Key Laboratory of Mathematical Sciences, Academy of Mathematics and Systems Science, CAS}
    \and Ruichen Qiu\instref{1}\institution{School of Mathematical Sciences, University of Chinese Academy of Sciences.}
    \and Yunfei Li\instref{1}\instref{2}
    \and Yichuan Cao\instref{1}\instref{2}
    \and Jiaqi Wang\instref{1}\instref{2}
    \and Junqi Liu\instref{1}\instref{2}
    \and Jinzhao Pan\institution{School of Mathematical Sciences, Tongji University}
    \and Lilu Zhao\institution{School of Mathematical Sciences, University of Science and Technology of China}
    \and David Kurniadi Angdinata\institution{University of East Anglia}
    \and Filippo A. E. Nuccio Mortarino Majno di Capriglio\institution{Université Jean Monnet Saint-Étienne}
    \and Jujian Zhang\institution{Rational Intelligence}
    \and Sirui Liu\instref{1}\instref{2}
    \and Ruyong Feng\instref{1}\instref{2}
    \and Lihong~Zhi\instref{1}\instref{2}
    \and Xiao-Shan~Gao\instref{1}\instref{2}\
}

\usepackage{enumitem}
\usepackage{pifont}
\newcommand{\yes}{\ding{51}}
\newcommand{\no}{\ding{55}}

\usepackage{subcaption}
\usepackage{listings}
\usepackage{float}  

\floatstyle{ruled}
\newfloat{listing}{tb}{lst}
\floatname{listing}{Listing}
\floatstyle{plain}
\newfloat{reviewcase}{tbp}{lor}
\floatname{reviewcase}{Case}
\DeclareCaptionStyle{ruled}{labelfont=normalfont,labelsep=colon,strut=off} 
\usepackage{amsfonts}
\usepackage{amsopn}
\definecolor{keywordcolor}{rgb}{0.7, 0.1, 0.1}
\definecolor{tacticcolor}{rgb}{0.0, 0.1, 0.6}
\definecolor{commentcolor}{rgb}{0.4, 0.4, 0.4}
\definecolor{symbolcolor}{rgb}{0.0, 0.1, 0.6}
\definecolor{sortcolor}{rgb}{0.1, 0.5, 0.1}
\definecolor{stringcolor}{rgb}{0.5, 0.3, 0.0}

\lstnewenvironment{leancode}[1][]{%
  \lstset{language=lean}%
  \lstset{mathescape=false,extendedchars=true}%
  #1%
}{}

\begin{document}
\maketitle
\begin{abstract}
Evaluating mathematical reasoning within a single subject requires problems that span different mathematical objects, prerequisites, and proof methods.
We introduce \bench{}, a Lean~4 benchmark of 474 source-attributed problems with 707 public proof obligations from 12 textbooks and monographs.
The collection covers elementary and analytic number theory, algebraic and local number theory, elliptic curves, Iwasawa theory, and $p$-adic Hodge theory, together with supporting commutative algebra.
Every problem includes paired informal and formal statements and reference proofs, supporting statement autoformalization, informal and formal proof generation, and proof autoformalization on the same mathematical content.
Our experiments evaluate formal proof generation in a fixed supplied context, with reference proofs withheld and success requiring completion of every public obligation of a problem, including constructions and instances.
Four proof-generating systems achieve whole-problem coverage of 54.9--92.4\% under a two-hour per-problem solving budget.
All four solve all 46 divisibility, congruence, and residue problems, whereas 33 of the 36 problems left unsolved by all four belong to algebraic number theory or arithmetic geometry.
The strongest system solves every problem solved by any of the other three.
These results identify differences and remaining gaps in coverage within number theory under the evaluated system configurations and supplied contexts.
The accompanying materials provide source attribution, formal targets, reference proofs, and problem-level solver outcomes and checkpoint evidence.
\end{abstract}

\section{Introduction}
Formal theorem-proving benchmarks provide test cases for systems that produce
proofs checkable by a proof assistant. In Lean~\citep{demoura2021lean} and
Mathlib~\citep{mathlib2020}, existing collections support evaluation on
Olympiad-style problems~\citep{zheng2022minif2f}, undergraduate textbook
mathematics~\citep{azerbayev2023proofnet}, and library-derived
theorems~\citep{yang2023leandojo}. Subject-focused benchmarks complement these
settings by making it possible to examine different proof methods and
mathematical prerequisites within a common domain.

Number theory offers substantial variety within such a domain. Problems about
integers, divisibility, and congruences lead to analytic estimates, number fields,
local fields, and arithmetic geometry. Their proofs involve concrete
calculation, inequalities and asymptotic arguments, algebraic structures, and
topological reasoning. Graduate textbooks and monographs further introduce
specialized objects such as Galois representations and period rings.
Bringing these branches together supports evaluation across different forms of
mathematical reasoning while retaining a shared subject focus.

We introduce \bench{}, a collection of 474 problems from 12 textbooks and
monographs, represented in Lean~4.29.1 with Mathlib~4.29.1. The collection spans
elementary and analytic number theory, algebraic and local number theory,
elliptic curves, Iwasawa theory, and $p$-adic Hodge theory, with supporting
commutative algebra. Every problem pairs an informal statement and proof with a
formal statement and reference proof. These paired materials allow the same
mathematical problems to support statement autoformalization, informal and
formal proof generation, and proof autoformalization. They also enable matched
comparisons of formal proof generation with and without informal proof guidance,
and provide reference implementations for studying proof strategies and the
Lean infrastructure required by each task.

The task context is essential to this use of advanced mathematical material.
Shared definitions and constructions make specialized source objects
expressible, while proof-only auxiliary results are maintained with the
reference solutions. Each problem has source attribution and an explicit list
of public proof obligations. Evaluation requires completion of the entire
problem, including dependent subproblems, constructions, and instances; the
474 problems contain 707 public obligations. Reference proofs remain outside
the proof-generation task context. Since supplied definitions and assumptions
determine the reasoning left to a solver, performance must be interpreted
relative to that context. Construction records and review status make the
formalizations inspectable, with Lean proof validity and agreement with the
mathematical source tracked separately.

The experiments in this paper evaluate formal proof generation by four systems
under a two-hour per-problem solving budget. Whole-problem coverage ranges from
54.9\% to 92.4\%. All four systems solve all 46 problems on divisibility,
congruences, and residues, whereas 33 of the 36 problems left unsolved by all
four belong to algebraic number theory or arithmetic geometry. The strongest
system solves every problem solved by any of the other three. These findings
locate differences and remaining gaps in observed coverage across mathematical
areas; they characterize the evaluated systems and supplied contexts rather
than an intrinsic ordering of mathematical difficulty.

Our contributions are threefold.
First, we provide a source-attributed number-theory benchmark spanning elementary
through graduate and monograph-level material, bringing diverse mathematical
objects and proof methods into a common evaluation setting.
Second, we provide complete paired informal and formal statements and reference
proofs for all 474 problems, supporting complementary reasoning and
formalization tasks on the same mathematical content.
Third, we evaluate four proof-generating systems under a fixed-context,
whole-problem protocol and analyze their coverage by mathematical topic,
difficulty tier, and overlap, with problem-level outcomes and checkpoint
evidence supporting further analysis.

\section{Related Work}
\paragraph{Formal mathematics benchmarks.}
Table~\ref{tab:benchmark-comparison} summarizes representative Lean benchmarks by mathematical level and scope, size, and available statements and reference proofs.
Competition, textbook, and library-derived collections establish complementary evaluation settings~\citep{zheng2022minif2f,tsoukalas2024putnam,azerbayev2023proofnet,yang2023leandojo}, while recent benchmarks extend coverage to specialized subjects and advanced or research mathematics~\citep{liu2025combibench,jiang2025fate,long2026cambench,ravi2026formalproofbench,gehrunger2026arxivlean,zheng2026reuf2f,arnal2026autoformbench}.
\bench{} brings together textbook and monograph number theory across its elementary, analytic, algebraic, local, and arithmetic-geometric branches, supporting comparisons among proof methods within a common domain.
Its complete paired informal and formal statements and reference proofs enable complementary reasoning and formalization tasks on the same mathematical problems.
The table records reference availability, independently of solver access; our proof-generation experiments withhold reference proofs.
Mathematical levels describe background rather than Lean proving difficulty, and benchmark sizes count entries in the cited versions rather than equal units of mathematical work.
\input{app/table_benchmark_comparison.tex}

\paragraph{Autoformalization.}
Autoformalization translates informal mathematical statements or proofs into a formal language.
ProofNet provides paired textbook materials and evaluates statement autoformalization~\citep{azerbayev2023proofnet}.
FormalMATH uses a human-in-the-loop autoformalization pipeline for benchmark construction, while CAM-Bench recovers local textbook dependencies before Lean formalization~\citep{yu2025formalmath,long2026cambench}.
AutoformBench extends evaluation to advanced mathematical sources and asks agents to construct supporting formal infrastructure~\citep{arnal2026autoformbench}.
Its source-present setting supplies source proofs, whereas its public source-free release omits those proofs.
\bench{} supplies the definitions and constructions needed to express its tasks and maintains proof-only support with the separate reference solutions.
Its complete paired materials support statement and proof autoformalization, as well as matched comparisons of formal proof generation with and without informal proof guidance.
The experiments in this paper evaluate formal proof generation; the other tasks are supported uses of the resource.

\paragraph{Neural theorem proving.}
Language-model-based theorem provers generate proofs using mathematical libraries, local context, and feedback from a proof assistant.
LeanDojo's ReProver combines premise retrieval with tactic generation~\citep{yang2023leandojo}, while DeepSeek-Prover-V2 uses reinforcement learning for subgoal decomposition~\citep{ren2025prover}.
miniCTX studies the use of project context, including number-theoretic and additive-combinatorial formalizations~\citep{hu2024minictx}.
Recent evaluations also examine general-purpose models operating through agentic harnesses on advanced mathematical tasks~\citep{ravi2026formalproofbench,arnal2026autoformbench,zheng2026reuf2f}.
These systems and settings differ in which premises, definitions, and intermediate results are available to the prover.
CAM-Bench requires completion of every proof hole in an exercise file~\citep{long2026cambench}; our evaluation similarly requires every public obligation of a problem to be completed, including construction and instance obligations.
We compare four proof-generating systems within a fixed supplied context and analyze whole-problem coverage across number-theoretic topics and difficulty tiers.
The resulting measurements describe the evaluated system configurations and the mathematical work remaining within that context.

\section{Dataset Scope and Distribution}
\label{sec:data}
\bench{} pairs informal and formal statements with informal and formal reference proofs for 474 mathematical problems.
Providing these four components allows the same mathematical content to support complementary evaluations of statement translation, mathematical reasoning, and formal proof implementation.
In each setting, the target component is withheld from the input and the necessary mathematical context is specified.
The collection supports four core tasks:
\begin{itemize}[itemsep=2pt, topsep=0pt, parsep=0pt, leftmargin=*]
\item \emph{Statement autoformalization}: translate an informal statement into a Lean statement, using the paired formal statement as a reference.
\item \emph{Informal proof generation}: produce a natural-language proof from an informal statement, with the paired informal proof providing a reference argument.
\item \emph{Formal proof generation}: complete a Lean statement within its supplied context, with formal reference proofs available for analysis and Lean checking the generated proof.
\item \emph{Proof autoformalization}: given an informal statement and proof together with the corresponding Lean statement and context, produce a Lean proof.
\end{itemize}
The paired materials also support end-to-end autoformalization from an informal statement, optionally with an informal proof, to a Lean statement and proof, as well as natural-language explanations of formal statements and proofs.
Using the same problems across these settings enables comparisons that help distinguish errors in statement translation, mathematical reasoning, and Lean implementation.
It also permits matched comparisons of formal proof generation with and without informal proof guidance.
Statement autoformalization requires assessment of semantic agreement, and informal proof generation requires assessment of mathematical validity; matching a reference text alone is insufficient for either task.

The experiments in this paper evaluate formal proof generation.
The solver receives informal and formal statements and their necessary context, and must complete every public proof obligation while preserving the supplied statements and definitions.
Reference proofs are kept outside the solver's task context.
The current release contains 707 public targets across the 474 problems.

We use the complete released problem as the evaluation unit.
A multipart exercise can introduce objects and assumptions that are shared by later parts, and a single formal target can itself combine several conclusions.
Treating these obligations as independent successes would give credit for partial completion and obscure the work required to solve the complete problem.
We therefore require every public proof hole in a problem to be filled, including any required instances.
This preserves the relationship between the parts and gives success a consistent meaning across different formal decompositions.
Section~\ref{sec:evaluation} specifies whole-problem verification and scoring.

The supplied context is part of this task definition.
Number-theoretic problems can rely on local notation and specialized objects whose definitions are needed before a claim can even be stated.
Retaining that context allows such problems to be evaluated without requiring the solver to reconstruct their statement infrastructure.
At the same time, supplied assumptions and supporting results determine which mathematical steps remain for the solver.
We therefore interpret performance relative to the released context, with its construction and review described in Section~\ref{sec:construction} and representative tasks in Appendix~\ref{sec:cases}.
The following subsections explain the mathematical scope and difficulty-classification policy; Appendix~\ref{sec:distribution-appendix} provides the detailed inventory.

\subsection{Mathematical sources and coverage}
Number theory provides a connected setting in which to evaluate several forms of mathematical reasoning.
Questions about integers and congruences lead to analytic estimates, algebraic structures, local fields, and arithmetic geometry, so a shared mathematical focus can still require substantially different proof methods.
The collection includes supporting commutative algebra because ideals, modules, and related structures are part of the language needed for these number-theoretic problems.
This scope allows evaluation across concrete arithmetic and structural arguments while retaining a common mathematical setting.

The textbook and monograph sources provide identifiable mathematical context for that evaluation.
Introductory problems make reasoning about explicit expressions and familiar definitions visible alongside arguments requiring graduate prerequisites.
Material on elliptic curves, Iwasawa theory, Euler systems, and $p$-adic Hodge theory extends the collection to settings where specialized objects and their relationships are central to stating and proving a result~\citep{greenberg1998,rubin2000,brinonconrad2009}.
This range is useful for examining how a proving system handles different mathematical backgrounds; the level of a source alone does not determine the difficulty of its Lean tasks.
Source attribution also makes it possible to inspect a formal problem against its mathematical setting, with the review process described in Section~\ref{sec:construction}.

Figure~\ref{fig:sources} relates the 12 sources to subject coverage and retained difficulty tiers.
We report source and subject separately because a book can contribute to several mathematical areas, and the same area can occur across different books.
For example, \emph{Algebraic Number Theory} contributes to four areas, whereas arithmetic geometry draws on several sources.
These two views support interpretation of solver coverage by both source context and mathematical content, rather than treating all problems as interchangeable entries in an aggregate score.
The unequal source sizes shown in the figure describe the released collection rather than a balanced sample of number theory.
Appendix~\ref{sec:distribution-appendix} gives the classification, counts, and source-grouping details; Section~\ref{sec:results} reports solver coverage by area.
\input{app/figure_sources.tex}

\subsection{Difficulty classification}
\label{sec:difficulty}
Difficulty tiers help distinguish patterns of solver coverage that an aggregate success rate can conceal.
Reporting easy, medium, and hard groups supports comparisons between systems, helps locate gaps for failure analysis, and shows where coverage changes as proving systems improve.
We adopt a three-stage policy for assigning and reviewing difficulty labels.

First, expert annotations provide the primary assessment of proof difficulty in the relevant mathematical setting.
These judgments take account of the background knowledge and preceding results on which an argument depends.
Second, a prerequisite check examines the actual task context to identify which definitions, assumptions, and supporting results are already supplied and which steps remain to be proved.
The label is reviewed against those remaining obligations, since a result that is difficult in isolation can become a direct consequence once its prerequisites are available.
Third, when the preceding assessments do not yield a clear label, reference-proof length provides a fallback for a provisional assignment.
This fallback supplies a reproducible basis for grouping otherwise unresolved cases, while preserving the distinction between expert judgment and a proof-size proxy.

The stages concern classification within the released mathematical context rather than a universal ordering of subjects by educational level.
Reference-proof length can reflect library support and implementation choices as well as mathematical reasoning, so fallback labels remain subject to review.
The tiers are not fitted to model success rates or solving time.
Figure~\ref{fig:sources}(b) shows the released tier distribution. Appendix~\ref{sec:distribution-appendix} gives the counts by source and describes the use of proof length for the Murty--Esmonde exercises.

\section{Construction Pipeline}
\label{sec:construction}
Constructing a benchmark task requires deciding which mathematical context to supply and which obligations to leave to the solver.
For textbook and monograph problems, this decision is particularly important because notation, objects, and earlier results can be implicit in the source exposition.
Our construction separates preservation of the mathematical task, preparation of its statement context, and validation of the resulting formalization.

\subsection{Preserving the mathematical task}
We make the objects, hypotheses, and conclusions of each problem explicit so that its formalization retains the work requested in its mathematical setting.
For multipart exercises, shared definitions and assumptions remain in a common context, allowing later parts to refer to objects introduced earlier.
This preserves the dependency between parts and supports the whole-problem evaluation unit defined in Section~\ref{sec:data}.
Informal annotations accompany the formal targets, including subsidiary obligations, to make the intended mathematical content accessible for inspection.

Source attribution and repair records allow changes to be assessed against the problem being formalized.
A replacement object, an added hypothesis, or a revised conclusion can change the mathematical task even when the resulting Lean file compiles.
Recording the source and the reason for a revision makes those choices reviewable and distinguishes mathematical repairs from organizational changes such as namespace normalization.
The annotations describe the released formal tasks; their presence alone does not certify agreement with the source.

\subsection{Separating statement context from proof support}
Specialized problems need enough mathematical infrastructure for their objects and claims to be meaningful.
We therefore separate definitions and constructions needed to state the problem from auxiliary results used only to prove it.
The former belong to the supplied task context; the latter belong with the reference solution.
The solver has no access to the reference proof files. The released task comments retain source-provided hints where present.

This boundary cannot be determined by checking whether a supporting declaration contains a proof.
An action on a completion requires compatibility and continuity facts, and a quotient construction requires a well-definedness argument.
Such proofs can be necessary to construct the objects in the statement.
Dependency review must instead ask whether the supplied result is needed to interpret those objects or provides a step that the task is intended to require from the solver.
Freezing the context together with the visible targets is essential because changing a supporting definition or result can change the task without changing its theorem signature.

Some formulations supply structural arithmetic facts as explicit assumptions.
This makes the remaining conditional claim precise, but it also fixes a narrower proof obligation than constructing the arithmetic objects and establishing every premise.
A successful proof establishes the stated consequence of those assumptions.
Review must therefore examine whether the assumptions preserve the intended task boundary and whether any essential conclusion has already been supplied.

\subsection{Validation and repair}
Formal validity and agreement with the source require different evidence.
Mechanical checks account for public proof holes, inspect forbidden declarations, validate metadata, and identify the source files being checked.
Lean checking addresses elaboration and proof validity, while mathematical review examines the objects, assumptions, quantifier order, conclusions, and agreement with the informal problem.
Checks for non-vacuity are necessary because an inconsistent premise or an incorrectly modeled object can make a formal claim provable without recovering the intended mathematics.

When review identifies a defect, repair records describe the source, the problem with the earlier formulation, and the replacement objects or assumptions.
The revised statement must be considered against both its Lean requirements and the mathematical concern that motivated the change.
Archived counterexamples can explain why an earlier version failed, but they do not certify its replacement.
Likewise, a repair record does not by itself constitute expert approval.

Reference proofs provide evidence of formal provability and can expose missing assumptions or incorrect interfaces during construction.
Under the repository's completion policy, a reference is complete only when its exact file compiles, contains no real \code{sorry} or \code{admit}, and its final targets use only the permitted standard Lean axioms.
Even a proof satisfying those conditions establishes the formal claim rather than its fidelity to a textbook source.
We therefore track reference-proof evidence and source-review status separately.
Appendix~\ref{sec:construction-records} describes how to locate each textbook exercise, its public targets, and its reference proof in the release.

\section{Evaluation Tasks and Protocol}
\label{sec:evaluation}
\subsection{Task context}
The solver receives one selected problem and its installed dependencies in a scratch environment, with reference solutions and other benchmark tasks excluded.
The task inventory and environment manifest identify the statement files, shared Lean sources, toolchain, and packages so that the mathematical context is fixed along with the targets.
This matters because changing a referenced definition can alter the task without changing a visible theorem signature.
Source textbooks and publicly accessible proofs may nevertheless have been encountered during model training.

The four systems were evaluated on all 474 problems in \bench{}, covering 707 formal proof targets.

\subsection{Whole-problem verification}
A submission succeeds only if it completes every public proof hole and passes verification while preserving the supplied task.
This rule includes all conjuncts of a target as well as obligations represented by separate declarations or anonymous instances.
For example, Apostol, Chapter~3, Exercise~25 combines two finite-sum identities in one target:
\begin{leancode}
theorem statement (n : Nat) :
    And
      ((Finset.Icc 1 n).sum (fun k => k / 2) = n ^ 2 / 4)
      ((Finset.Icc 1 n).sum (fun k => k / 3)
        = n * (n - 1) / 6) := by
  sorry
\end{leancode}
The excerpt expands summation notation into ASCII Lean syntax and omits imports and the outer namespace.
Proving only one identity does not complete the problem, even though the file has a single target declaration.

Verification also preserves the boundary set by the supplied premises.
In Rubin, Corollary~6.4 (NT-0386), the setup supplies a finite-kernel consequence of Leopoldt's conjecture, and the target derives finiteness of the strict Selmer-group carrier.
An accepted proof establishes that conditional consequence, not the supplied arithmetic premise.
Appendix~\ref{sec:cases} gives the full excerpts and a further example combining a module structure with topological requirements.

The experimental verifier compiles the submission and audits the resulting declarations in a separate Lean process.
It checks original declaration types, including anonymous instances, preserves supplied data definitions without construction holes, and restricts transitive axioms to \code{propext}, \code{Classical.choice}, and \code{Quot.sound}.
Each of the 1,357 model--problem successes in Section~\ref{sec:results} has an accepted checkpoint with a successful Lean replay verdict recorded by the experimental runner.
Implementation details and the distinction from maintenance grading tools are recorded in Appendix~\ref{sec:evaluation-details}.

\subsection{Evaluation settings and metric}
The experimental manifests specify two CPU cores, a 16\,GiB per-process address-space limit, and a 7,200-second solving budget.
All four systems ran through Codex CLI 0.167.0 with the same initial task
prompt template. We set the reasoning effort to \texttt{high} for GPT-6.1-Sol
and GPT-6-Luna and to \texttt{max} for Kimi K3.1 Pro and DeepSeek V4.1 Flash.
The prompt instructed each system to fill every proof or construction hole
and allowed it to inspect the local Lean libraries and run the checker.
After an unsuccessful submission, the runner returned the verifier status,
available diagnostics, and remaining time so the system could revise its proof.
Reported times use the runner's submission time, capped at that budget, rather than uncapped elapsed time at the freeze checkpoint.
The distinction affects one accepted checkpoint whose recorded freeze time exceeds the budget by 0.054 seconds; Appendix~\ref{sec:evaluation-details} gives the timing record.
The solving window and verifier timeout are separate budgets.

Let $\mathcal{P}$ be the frozen set of 474 problems and $H_p$ the ordered source holes of problem $p$.
For system configuration $m$, define
\[
\begin{aligned}
 A_{m,p}&=\begin{cases}
 1 & \text{if a timely candidate fills every hole in }H_p\\
   & \text{and passes whole-problem verification},\\
 0 & \text{otherwise},
 \end{cases}\\
 C_m&=\frac{1}{474}\sum_{p\in\mathcal{P}} A_{m,p}.
\end{aligned}
\]
A timely candidate is one accepted under the capped submission-time rule above.
Unsubmitted problems contribute zero, and no partial-target credit is given.
$C_m$ measures whole-problem coverage under the stated budget, rather than a single-generation pass rate or the success rate of independent internal proof attempts.
Equal wall-clock windows do not imply equal token expenditure, inference compute, or monetary cost.
The results compare complete system configurations, including tools and search procedures.

\subsection{Observed solver coverage}
\label{sec:results}
We report four proof-generating systems on the complete experimental corpus under the stated solving budget.
Figure~\ref{fig:solver-summary} compares their verified whole-problem coverage, and Figure~\ref{fig:areas} shows how that coverage overlaps within each mathematical area.
GPT-6.1-Sol solved 438 of 474 problems (92.4\%), GPT-6-Luna 260 (54.9\%), Kimi K3.1 Pro 349 (73.6\%), and DeepSeek V4.1 Flash 310 (65.4\%).
Appendix Table~\ref{tab:topics} gives the detailed counts by topic and difficulty tier.
\input{app/figure_solver_coverage.tex}

All four systems solved all 46 problems on divisibility, congruences, and residues.
For prime distribution and summatory estimates, every one of the 27 problems had a verified solution, but only nine were solved by all four.
In class field theory and reciprocity, 10 of 43 problems had no verified model solution, the largest such count for any topic.
The source and the supplied hypotheses matter here: all four systems solved the nine conditional Rubin tasks, including the Selmer-group consequence described in Section~\ref{sec:evaluation}.

Of the 36 problems without a verified model solution, three are labeled easy, five medium, and 28 hard.
These counts represent 2.5\% (3/122), 2.5\% (5/197), and 18.1\% (28/155) of the respective tiers.
All four systems solved 49 of the 155 hard problems.
The hard tier thus contains both problems solved by every evaluated system and most of the problems left open by all four.

\paragraph{Collective coverage.}
At least one system solved 438 of the 474 problems (92.4\%).
Comparison by problem identifier shows that Sol solved every problem solved by any of the other three systems.
All four systems solved 256 problems, one to three systems solved 182, and 36 had no verified solution.

\paragraph{What the breakdowns establish.}
Algebraic number theory accounts for 10 of the 36 problems without a verified solution and arithmetic geometry for 23, together accounting for $33/36$ (91.7\%).
This observation locates gaps in measured coverage; it does not establish an intrinsic ranking of mathematical topics.
Likewise, success on the conditional Rubin tasks measures reasoning from the supplied interfaces.
The four systems' agreement on the 46 divisibility, congruence, and residue problems does not distinguish model reasoning from work already handled by installed automation.
No fixed tactic-only baseline or trace-based failure taxonomy is reported in this study.

\section{Conclusion}
\bench{} provides 474 source-attributed Lean~4 problems with 707 public proof obligations across number theory and supporting algebra, with matching reference-solution files for all 474 problems.
Its paired informal and formal statements and proofs support statement autoformalization, informal and formal proof generation, and proof autoformalization.
The formal proof-generation evaluation combines explicit mathematical context with whole-problem verification.
The four-system evaluation illustrates how coverage varies across mathematical areas and difficulty groups, supporting targeted analysis of remaining gaps in formal proof generation.
The collection also provides a resource for inspecting statement formalizations and developing arithmetic libraries.

The collection has uneven source coverage, context-dependent proof requirements, and difficulty labels that have not been empirically calibrated.
It is a public benchmark without a hidden test set, and overlap with model training material cannot be ruled out.
Further expert review of source fidelity and shared statement foundations, together with independent release validation, will strengthen the benchmark and the interpretation of future evaluations.

\section*{Acknowledgment}
This paper is supported by the Strategic Priority Research Program of CAS (XDA0480501 and XDA0480502).

\bibliographystyle{KLMM/klmm}
\bibliography{refs}

\clearpage
\appendix
\section{Artifacts and Reproduction}
For new experiments, the answer-free benchmark with natural-language descriptions of the Lean statements is available from \url{https://github.com/MechMath/LeanNTBench/releases/tag/paper-v1.0}. 
To reproduce the reported results, run the following commands from a clone of the repository:
\begin{verbatim}
git switch --detach paper-v1.0
python3 scripts/release.py check
python3 reproduction/paper-1202/check.py
\end{verbatim}
The first Python command checks the frozen source files. The second reconstructs
the 1,896 system--problem outcomes, checks the archived checkpoints and proof
hashes for the 1,357 successes, and reproduces the coverage counts by topic,
area, and difficulty. Instructions for replaying an individual proof in Lean
are provided in \path{verification/proved-release/README.md}.

\section{Representative Task Details}
\label{sec:cases}
\paragraph{Finite-sum identities.}
Apostol, Chapter~3, Exercise~25 asks for identities involving integer parts:
\[
\sum_{k=1}^{n}\left\lfloor\frac{k}{2}\right\rfloor
=\left\lfloor\frac{n^2}{4}\right\rfloor,
\qquad
\sum_{k=1}^{n}\left\lfloor\frac{k}{3}\right\rfloor
=\left\lfloor\frac{n(n-1)}{6}\right\rfloor.
\]
The Lean statement uses natural-number division and packages both identities in a conjunctive target.
A successful submission must establish both parts; counting declarations alone does not count informal subproblems.
The following excerpt expands summation notation into \code{Finset.sum} and uses ASCII Lean syntax; imports and the outer namespace are omitted.
\begin{leancode}
theorem statement (n : Nat) :
    And
      ((Finset.Icc 1 n).sum (fun k => k / 2) = n ^ 2 / 4)
      ((Finset.Icc 1 n).sum (fun k => k / 3)
        = n * (n - 1) / 6) := by
  sorry
\end{leancode}

\paragraph{A module structure with topology.}
Greenberg, Exercise~1.1 (NT-0204), concerns a $p$-primary abelian group with the discrete topology.
It combines eventual stabilization along a convergent sequence of integers in $\mathbb Z_p$ with the existence of a $\mathbb Z_p$-module structure and continuity of its scalar action.
The task asks for a structure and topological reasoning, rather than a single algebraic identity.
Fixing the topology and the convergence hypothesis is essential to the intended statement.
With notation expanded into ASCII Lean syntax, the module-construction part of the conclusion is:
\begin{leancode}
Exists (fun inst : Module (PadicInt p) A =>
  letI := inst
  And
    (forall a : A, Exists (fun n0 : Nat =>
      HSMul.hSMul z a = HSMul.hSMul (zn n0 : Int) a))
    (Continuous (fun q : Prod (PadicInt p) A =>
      HSMul.hSMul q.1 q.2)))
\end{leancode}
This existential is part of the same target as eventual stabilization, so a proof of stabilization alone does not solve the problem.

\paragraph{Conditional arithmetic consequences.}
Rubin, Corollary~6.4 (NT-0386), uses a setup containing an exact sequence, a strict-subgroup inclusion, localization data, and a consequence of Leopoldt's conjecture asserting finiteness of a kernel.
The target derives finiteness of the strict Selmer-group carrier.
This abstract consequence is distinct from constructing the arithmetic objects and establishing every supplied premise.
It should be evaluated and reported with its conditional context; the source's advanced subject alone does not specify the work left to the solver.
With the setup defined in the statement file, the public target is:
\begin{leancode}
theorem cor_6_4
    {SKWstar : Type*} [AddCommGroup SKWstar]
    {ULcomp LQp : Type*}
    [AddCommGroup ULcomp] [AddCommGroup LQp]
    (leop : AddMonoidHom ULcomp LQp)
    (hsetup : Cor64Setup SKWstar leop) :
    Function.Injective leop -> Finite SKWstar := by
  sorry
\end{leancode}
In particular, the setup supplies \code{Function.Injective leop -> Finite (AddMonoidHom.ker locp)}.
The measured work is to connect this supplied finite kernel to the strict Selmer-group carrier, rather than to establish that arithmetic premise.

\section{Evaluation Implementation and Timing Details}
\label{sec:evaluation-details}
The maintenance checkout examined in the artifact review uses \path{scripts/grade.py} to fill source holes, invoke Lean, check target counts, and inspect transitive axioms.
The four experimental solver runs instead used \path{evaluation/grader.py}, which starts a separate Lean process running \path{evaluation/Audit.lean} after compilation.
The audit replays new declarations and performs the type, definition-preservation, and axiom checks summarized in Section~\ref{sec:evaluation}.

The 24 experimental run manifests specify the resource settings reported in the main text.
The runner records both elapsed time at the freeze checkpoint and a submission time capped at the solving budget.
For one accepted checkpoint, Sol on NT-0377, it recorded a deadline stop, a freeze time of 7,200.054 seconds, and a submission time of 7,200 seconds.
All other counted successes have recorded freeze times within the budget.
Docker memory limits and verifier timeouts in maintenance tooling serve a separate purpose from the experimental solving budget.
End-to-end validation of the Docker release environment remains outstanding.

\section{Textbook Sources and Reference Proofs}
\label{sec:construction-records}
\paragraph{Textbook sources.}
Each problem is attributed to one of the 12 textbooks and monographs in Figure~\ref{fig:sources}.
The source citation in its Lean file identifies the exercise, theorem, or proposition, with chapter, section, or page information where available.
The same problem identifier links the Lean statement to its informal proof and Lean reference solution in the \href{https://github.com/MechMath/LeanNTBench/tree/paper-v1.0}{paper release}.
For examples in which the released task changes a printed hypothesis or conclusion, see Appendix~\ref{sec:textbook-variants}.

\paragraph{Task packaging.}
Each problem has a stable identifier of the form \code{NT-XXXX}, with a header recording its source location, difficulty tier, and public target list.
Every real proof hole must be accounted for in that list.
The task export preserves informal annotations in the source comments.
The repository stores statements in \code{Bench/}, shared statement definitions and constructions in \code{Common/}, and reference proofs in \code{solutions/}.
The reported shared foundation contains 426 Lean modules.
Source-book preambles can repeat declarations across exercises, so standalone compilation does not imply compatibility as one library.
Normalization wraps each problem in a distinct outer namespace and generates an aggregate import file; staging helpers and archived drafts are excluded from that inventory.
An aggregate library build is a separate check from individual compilation.

\paragraph{Interface metadata.}
Normalized metadata marks 454 problems as \code{none}, five as \code{concrete}, and 15 as \code{conditional}.
Conditional statements explicitly assume structural facts concerning objects whose intended realization may require additional development.
Concrete markers record statement constructions.
These values support inspection and reporting; \code{none} does not certify that a theorem has no abstract assumptions.

\paragraph{Reference proofs.}
Each of the 474 problems has both an informal reference proof and a Lean reference solution.
The reference audits match all 707 public target declarations across these solutions and check that their transitive axiom dependencies are permitted.
For a multipart exercise, this includes each listed construction or instance as well as its theorem statements.

\section{When the Released Task Differs from the Textbook}
\label{sec:textbook-variants}
The following examples identify the textbook exercise and the mathematical obligation that is scored in \bench{}.
The problem identifiers link to the release index entries, which point to the Lean statements and reference proofs.

\paragraph{Correcting a product index.}
Apostol, Chapter~14, Exercise~4 (\href{https://github.com/MechMath/LeanNTBench/blob/paper-v1.0/informal-proofs/proofs/NT-0018.md}{NT-0018}), relates an infinite product to a power series.
At $x=0$ and $z=1/2$, starting the product at the printed lower limit $m=1$ gives $1$, while the series sums to $2$.
The released task starts at $m=0$, supplying the missing factor $(1-z)^{-1}$, and asks for the identity for all complex $x,z$ with $|x|,|z|<1$.

\paragraph{Correcting arithmetic conditions.}
Silverman and Tate, Exercise~3.7(c) (\href{https://github.com/MechMath/LeanNTBench/blob/paper-v1.0/informal-proofs/proofs/NT-0394.md}{NT-0394}), classifies the rational torsion on $y^2=x^3+Dx$ for nonzero integers $D$.
At $D=-4$, the three roots $0,2,-2$ give three distinct rational points of order two, although $-4$ is not a negative fourth power.
The released classification uses the negative-square condition $D=-d^2$ for the branch with torsion group $(\mathbb{Z}/2\mathbb{Z})^2$, consistent with Exercise~4.9(b) of the same book.

In Murty and Esmonde, Exercise~6.5.24 (\href{https://github.com/MechMath/LeanNTBench/blob/paper-v1.0/informal-proofs/proofs/NT-9032.md}{NT-9032}), the printed congruence $p\equiv11\pmod{12}$ admits $p=11$, $n=1$: here $p>3^n$ but $\mathbb{Q}(\sqrt{-11})$ has trivial ideal class group.
The released task uses $p\equiv5\pmod{12}$ and asks for an ideal class of order greater than $n$ whenever $p>3^n$.

\paragraph{Changing the conclusion.}
In Neukirch, Chapter~IV, \S4, Exercise~4 (\href{https://github.com/MechMath/LeanNTBench/blob/paper-v1.0/informal-proofs/proofs/NT-0299.md}{NT-0299}), the released transitivity assertion concerns microprimes lying over the \emph{same} base microprime.
Part~(c) asks for uniqueness above the restriction to the decomposition field and for a formula equating the relative residue degree with the subgroup index. The printed unramifiedness assertion does not follow from the abstract hypotheses.

\paragraph{Proving a counterexample.}
For Brinon and Conrad, Exercise~4.5.3(2) (\href{https://github.com/MechMath/LeanNTBench/blob/paper-v1.0/informal-proofs/proofs/NT-0141.md}{NT-0141}), the public target is a disproof of the asserted closure under multiplication.
Take $p=3$ and a perfect valuation domain of characteristic three with an open principal ideal $(r)$ generated by a nonzero nonunit.
Writing $[\,\cdot\,]$ for the Teichm\"uller lift, the solver must prove that $q=3^{-1}[r^3]$ belongs to the specified neighborhood $U_{1,(r)}$ in the localized Witt ring and that $q^2$ does not.
The witness and both membership claims are part of the Lean target.

\section{Detailed Dataset Distribution}
\label{sec:distribution-appendix}
The current inventory contains 474 problem files and 707 public targets; 137 files (28.9\%) have multiple targets, with at most eight in one file.
A target can express a conjunction, and anonymous instances are included when they are public obligations.
The four-system results in Section~\ref{sec:evaluation} use this same inventory of formal targets.

Each problem receives one primary area and one of the 20 topics listed in Table~\ref{tab:topics}.
The assignments use the formal targets, with the shared mathematical object and source chapter resolving multipart cases.
Classical arithmetic (100 problems) covers divisibility, congruences, arithmetic functions, finite sums, quadratic forms, Diophantine equations, and approximation.
Analytic number theory (73) includes prime distribution, summatory estimates, Dirichlet series and $L$-functions, characters and exponential sums, partitions, and theta functions.
Algebraic foundations (76) covers commutative algebra, groups, Galois theory, and group cohomology.
Algebraic number theory (95) covers number fields and ideals, local fields and valuations, and class field theory and reciprocity.
Arithmetic geometry (130) includes elliptic curves, rational points, heights and descent, isogenies and pairings, Selmer groups, Iwasawa theory, Euler systems, Galois representations, and period rings.

Figure~\ref{fig:sources} orders sources by problem count, ranging from 99 problems in \emph{Algebraic Number Theory} to eight in \emph{Foundations of Analytic Number Theory}.
Panel (a) gives the problem count for each source and subject area, leaving cells blank when the count is zero.
Panel (b) stacks counts by difficulty tier on a common scale, with source totals at the bar ends.
The retained tiers contain 122 easy, 197 medium, and 155 hard problems.
For example, \emph{Introduction to Commutative Algebra} contains 21 easy problems out of 36, while \emph{The Arithmetic of Elliptic Curves} contains 20 hard problems out of 31.
For the 44 exercises from Murty and Esmonde, the released labels use reference-proof length: fewer than 150 lines for easy, 150--600 for medium, and more than 600 for hard.
Proof length depends in part on the available library and the choice of implementation. The reported tiers are descriptive labels, not estimates fitted to solver performance.
Section~\ref{sec:difficulty} describes the criteria for assigning and reviewing difficulty.
Table~\ref{tab:book-tiers} reports the problem count, public target count, and difficulty breakdown for each of the 12 books. Table~\ref{tab:interfaces} gives the number of problems and public targets for each interface label.

\input{app/table_book_tiers.tex}
\input{app/table_interfaces.tex}

\begin{table}[tbp]
\centering\footnotesize
\caption{Verified whole-problem solutions by primary topic and inventory difficulty. The four model columns count verified solutions. \emph{All} and \emph{None} count problems solved by every system and by none of the four, respectively. Each panel covers the same 474 problems.}
\label{tab:topics}
\setlength{\tabcolsep}{3pt}
\begin{tabular*}{\linewidth}{@{\extracolsep{\fill}}lrrrrrrr@{}}
\toprule
Primary topic & Total & Sol & Luna & Kimi & DeepSeek & All & None \\
\midrule
\TopicRows
\midrule
Difficulty tier & Total & Sol & Luna & Kimi & DeepSeek & All & None \\
\midrule
\TierRows
\bottomrule
\end{tabular*}
\end{table}

\end{document}

%% file: app/table_difficulty.tex
\newcommand{\TopicRows}{%
\multicolumn{8}{@{}l}{\textit{Classical arithmetic}} \\
Divisibility, congruences and residues & 46 & 46 & 46 & 46 & 46 & 46 & 0 \\
Arithmetic functions and finite sums & 13 & 13 & 12 & 13 & 13 & 12 & 0 \\
Quadratic forms and Diophantine equations & 34 & 34 & 18 & 32 & 27 & 18 & 0 \\
Diophantine approximation and transcendence & 7 & 7 & 4 & 5 & 5 & 4 & 0 \\
\multicolumn{8}{@{}l}{\textit{Analytic number theory}} \\
Prime distribution and summatory estimates & 27 & 27 & 9 & 17 & 13 & 9 & 0 \\
Dirichlet series, zeta and $L$-functions & 23 & 23 & 18 & 21 & 21 & 18 & 0 \\
Characters and exponential sums & 16 & 15 & 10 & 14 & 14 & 10 & 1 \\
Partitions and theta functions & 7 & 7 & 3 & 4 & 3 & 3 & 0 \\
\multicolumn{8}{@{}l}{\textit{Algebraic foundations}} \\
Commutative algebra & 36 & 36 & 32 & 36 & 35 & 32 & 0 \\
Groups, Galois theory and group cohomology & 40 & 38 & 21 & 30 & 25 & 20 & 2 \\
\multicolumn{8}{@{}l}{\textit{Algebraic number theory}} \\
Number fields, ideals and arithmetic algebras & 40 & 40 & 13 & 28 & 21 & 12 & 0 \\
Local fields and valuations & 12 & 12 & 9 & 10 & 9 & 9 & 0 \\
Class field theory and reciprocity & 43 & 33 & 11 & 19 & 13 & 11 & 10 \\
\multicolumn{8}{@{}l}{\textit{Arithmetic geometry}} \\
Elliptic curves, isogenies and pairings & 17 & 11 & 7 & 8 & 8 & 7 & 6 \\
Elliptic curves over finite and local fields & 16 & 11 & 2 & 6 & 4 & 2 & 5 \\
Rational points, heights and descent & 27 & 23 & 4 & 10 & 7 & 4 & 4 \\
Period rings and their construction & 13 & 13 & 8 & 10 & 8 & 7 & 0 \\
Galois representations and $p$-adic Hodge theory & 39 & 33 & 21 & 26 & 26 & 21 & 6 \\
Iwasawa theory and Selmer groups & 9 & 7 & 3 & 5 & 3 & 2 & 2 \\
Euler systems and Kolyvagin classes & 9 & 9 & 9 & 9 & 9 & 9 & 0 \\
\midrule
Total & 474 & 438 & 260 & 349 & 310 & 256 & 36 \\
}
\newcommand{\TierRows}{%
Easy & 122 & 119 & 93 & 108 & 100 & 90 & 3 \\
Medium & 197 & 192 & 118 & 157 & 146 & 117 & 5 \\
Hard & 155 & 127 & 49 & 84 & 64 & 49 & 28 \\
}

%% file: app/table_benchmark_comparison.tex
\begin{table}[tbp]
\centering\footnotesize
\caption{Selected Lean benchmarks: established reference points and recent collections relevant to source-based, domain-specific, or context-dependent proving.
Size counts benchmark instances in the cited version.
IS/FS: informal/formal statements; IP/FP: informal/formal reference proofs available with the benchmark.
An asterisk marks partial FP coverage; \bench{} provides formal reference proofs for all 474 problems.
HS: high school; UG: undergraduate; Grad: graduate.}
\label{tab:benchmark-comparison}
\begin{tabular*}{\linewidth}{@{\hspace{5pt}\extracolsep{\fill}} l l r c c c c @{\hspace{5pt}}}
\toprule
Benchmark & Mathematical level / scope & Size & IS & FS & IP & FP \\
\midrule
miniF2F~\citeyearpar{zheng2022minif2f} & HS olympiad & 488 & \yes & \yes & \no & \yes$^{*}$ \\
ProofNet~\citeyearpar{azerbayev2023proofnet} & UG & 371 & \yes & \yes & \yes & \no \\
LeanDojo~\citeyearpar{yang2023leandojo} & Mixed levels & 98,734 & \no & \yes & \no & \yes \\
PutnamBench~\citeyearpar{tsoukalas2024putnam} & UG competition & 640 & \yes & \yes & \no & \no \\
miniCTX~\citeyearpar{hu2024minictx} & Mixed levels & 376 & \no & \yes & \no & \yes$^{*}$ \\
ProverBench~\citeyearpar{ren2025prover} & HS--UG & 325 & \yes & \yes & \no & \no \\
FormalMATH~\citeyearpar{yu2025formalmath} & HS--UG & 5,560 & \yes & \yes & \yes & \no \\
CombiBench~\citeyearpar{liu2025combibench} & School--UG (combinatorics) & 100 & \yes & \yes & \no & \no \\
FATE~\citeyearpar{jiang2025fate} & UG--Grad (algebra) & 350 & \yes & \yes & \no & \no \\
FormalProofBench~\citeyearpar{ravi2026formalproofbench} & Advanced UG--Grad & 200 & \yes & \yes & \no & \no \\
CAM-Bench~\citeyearpar{long2026cambench} & UG--Grad (computational mathematics) & 778 & \yes & \yes & \no & \no \\
ArXivLean~\citeyearpar{gehrunger2026arxivlean} & Research & 41 & \yes & \yes & \no & \no \\
ReuF2F~\citeyearpar{zheng2026reuf2f} & UG research & 244 & \yes & \yes & \no & \no \\
AutoformBench~\citeyearpar{arnal2026autoformbench} & Grad--research & 341 & \yes & \yes & \yes & \no \\
\midrule
\bench & UG--Grad (number theory) & 474 & \yes & \yes & \yes & \yes \\
\bottomrule
\end{tabular*}
\end{table}

%% file: app/figure_sources.tex
\begin{figure}[t]
\centering
\begin{tikzpicture}[x=1pt,y=.6pt,font=\scriptsize]
\node[font=\scriptsize\bfseries] at (80,55) {(a) Subject coverage};
\node[font=\scriptsize\bfseries] at (380,55) {(b) Difficulty (problem counts)};
\node[anchor=west,inner sep=0pt,font=\scriptsize\bfseries] at (184,27) {Source};
\path[fill=green!65!white] (336,23) rectangle (341,31);
\node[anchor=west,inner sep=2pt,font=\tiny] at (341,27) {Easy};
\path[fill=blue!65!white] (368,23) rectangle (373,31);
\node[anchor=west,inner sep=2pt,font=\tiny] at (373,27) {Medium};
\path[fill=red!65!white] (412,23) rectangle (417,31);
\node[anchor=west,inner sep=2pt,font=\tiny] at (417,27) {Hard};
\node[align=center,font=\tiny\bfseries] at (16.0,27) {Classical\\arithmetic};
\node[align=center,font=\tiny\bfseries] at (48.0,27) {Analytic\\NT};
\node[align=center,font=\tiny\bfseries] at (80.0,27) {Algebraic\\foundations};
\node[align=center,font=\tiny\bfseries] at (112.0,27) {Algebraic\\NT};
\node[align=center,font=\tiny\bfseries] at (144.0,27) {Arithmetic\\geometry};
\path[fill=black!3] (160,-12) rectangle (428,12);
\path[fill=black!3] (160,-60) rectangle (428,-36);
\path[fill=black!3] (160,-108) rectangle (428,-84);
\path[fill=black!3] (160,-156) rectangle (428,-132);
\path[fill=black!3] (160,-204) rectangle (428,-180);
\path[fill=black!3] (160,-252) rectangle (428,-228);
\draw[black!14,line width=.25pt] (160,12) -- (428,12);
\draw[black!14,line width=.25pt] (160,-12) -- (428,-12);
\draw[black!14,line width=.25pt] (160,-36) -- (428,-36);
\draw[black!14,line width=.25pt] (160,-60) -- (428,-60);
\draw[black!14,line width=.25pt] (160,-84) -- (428,-84);
\draw[black!14,line width=.25pt] (160,-108) -- (428,-108);
\draw[black!14,line width=.25pt] (160,-132) -- (428,-132);
\draw[black!14,line width=.25pt] (160,-156) -- (428,-156);
\draw[black!14,line width=.25pt] (160,-180) -- (428,-180);
\draw[black!14,line width=.25pt] (160,-204) -- (428,-204);
\draw[black!14,line width=.25pt] (160,-228) -- (428,-228);
\draw[black!14,line width=.25pt] (160,-252) -- (428,-252);
\draw[black!14,line width=.25pt] (160,-276) -- (428,-276);
\node[anchor=west,align=left,text width=144pt,inner sep=0pt,font=\bfseries\scriptsize] at (184,0) {\em Algebraic Number Theory};
\path[fill=blue!20!white] (0,-12.0) rectangle (32,12.0);
\node[text=black] at (16.0,0) {1};
\path[fill=blue!20!white] (32,-12.0) rectangle (64,12.0);
\node[text=black] at (48.0,0) {3};
\path[fill=blue!20!white] (64,-12.0) rectangle (96,12.0);
\node[text=black] at (80.0,0) {32};
\path[fill=blue!20!white] (96,-12.0) rectangle (128,12.0);
\node[text=black] at (112.0,0) {63};
\path[fill=white] (128,-12.0) rectangle (160,12.0);
\path[fill=green!65!white] (336,-9) rectangle (358.4,9);
\path[fill=blue!65!white] (358.4,-9) rectangle (385.59999999999997,9);
\path[fill=red!65!white] (385.59999999999997,-9) rectangle (415.2,9);
\node[anchor=west,inner sep=2pt,font=\tiny] at (415.2,0) {99};
\node[anchor=west,align=left,text width=144pt,inner sep=0pt,font=\bfseries\scriptsize] at (184,-24) {\em Introduction to Analytic Number Theory};
\path[fill=blue!20!white] (0,-36.0) rectangle (32,-12.0);
\node[text=black] at (16.0,-24) {18};
\path[fill=blue!20!white] (32,-36.0) rectangle (64,-12.0);
\node[text=black] at (48.0,-24) {51};
\path[fill=white] (64,-36.0) rectangle (96,-12.0);
\path[fill=white] (96,-36.0) rectangle (128,-12.0);
\path[fill=white] (128,-36.0) rectangle (160,-12.0);
\path[fill=green!65!white] (336,-33) rectangle (336.8,-15);
\path[fill=blue!65!white] (336.8,-33) rectangle (375.20000000000005,-15);
\path[fill=red!65!white] (375.20000000000005,-33) rectangle (391.20000000000005,-15);
\node[anchor=west,inner sep=2pt,font=\tiny] at (391.20000000000005,-24) {69};
\node[anchor=west,align=left,text width=144pt,inner sep=0pt,font=\bfseries\scriptsize] at (184,-48) {\em $p$-adic Hodge Theory};
\path[fill=white] (0,-60.0) rectangle (32,-36.0);
\path[fill=white] (32,-60.0) rectangle (64,-36.0);
\path[fill=white] (64,-60.0) rectangle (96,-36.0);
\path[fill=white] (96,-60.0) rectangle (128,-36.0);
\path[fill=blue!20!white] (128,-60.0) rectangle (160,-36.0);
\node[text=black] at (144.0,-48) {52};
\path[fill=green!65!white] (336,-57) rectangle (344.8,-39);
\path[fill=blue!65!white] (344.8,-57) rectangle (360.8,-39);
\path[fill=red!65!white] (360.8,-57) rectangle (377.6,-39);
\node[anchor=west,inner sep=2pt,font=\tiny] at (377.6,-48) {52};
\node[anchor=west,align=left,text width=144pt,inner sep=0pt,font=\bfseries\scriptsize] at (184,-72) {\em Elementary Number Theory};
\path[fill=blue!20!white] (0,-84.0) rectangle (32,-60.0);
\node[text=black] at (16.0,-72) {40};
\path[fill=blue!20!white] (32,-84.0) rectangle (64,-60.0);
\node[text=black] at (48.0,-72) {9};
\path[fill=white] (64,-84.0) rectangle (96,-60.0);
\path[fill=white] (96,-84.0) rectangle (128,-60.0);
\path[fill=white] (128,-84.0) rectangle (160,-60.0);
\path[fill=green!65!white] (336,-81) rectangle (358.4,-63);
\path[fill=blue!65!white] (358.4,-81) rectangle (368.0,-63);
\path[fill=red!65!white] (368.0,-81) rectangle (375.2,-63);
\node[anchor=west,inner sep=2pt,font=\tiny] at (375.2,-72) {49};
\node[anchor=west,align=left,text width=144pt,inner sep=0pt,font=\bfseries\scriptsize] at (184,-96) {\em Problems in Algebraic Number Theory};
\path[fill=blue!20!white] (0,-108.0) rectangle (32,-84.0);
\node[text=black] at (16.0,-96) {17};
\path[fill=blue!20!white] (32,-108.0) rectangle (64,-84.0);
\node[text=black] at (48.0,-96) {2};
\path[fill=white] (64,-108.0) rectangle (96,-84.0);
\path[fill=blue!20!white] (96,-108.0) rectangle (128,-84.0);
\node[text=black] at (112.0,-96) {25};
\path[fill=white] (128,-108.0) rectangle (160,-84.0);
\path[fill=green!65!white] (336,-105) rectangle (352.8,-87);
\path[fill=blue!65!white] (352.8,-105) rectangle (365.6,-87);
\path[fill=red!65!white] (365.6,-105) rectangle (371.20000000000005,-87);
\node[anchor=west,inner sep=2pt,font=\tiny] at (371.20000000000005,-96) {44};
\node[anchor=west,align=left,text width=144pt,inner sep=0pt,font=\bfseries\scriptsize] at (184,-120) {\em Rational Points on Elliptic Curves};
\path[fill=blue!20!white] (0,-132.0) rectangle (32,-108.0);
\node[text=black] at (16.0,-120) {9};
\path[fill=white] (32,-132.0) rectangle (64,-108.0);
\path[fill=blue!20!white] (64,-132.0) rectangle (96,-108.0);
\node[text=black] at (80.0,-120) {2};
\path[fill=blue!20!white] (96,-132.0) rectangle (128,-108.0);
\node[text=black] at (112.0,-120) {1};
\path[fill=blue!20!white] (128,-132.0) rectangle (160,-108.0);
\node[text=black] at (144.0,-120) {31};
\path[fill=green!65!white] (336,-129) rectangle (336.8,-111);
\path[fill=blue!65!white] (336.8,-129) rectangle (359.2,-111);
\path[fill=red!65!white] (359.2,-129) rectangle (370.4,-111);
\node[anchor=west,inner sep=2pt,font=\tiny] at (370.4,-120) {43};
\node[anchor=west,align=left,text width=144pt,inner sep=0pt,font=\bfseries\scriptsize] at (184,-144) {\em Introduction to Commutative Algebra};
\path[fill=white] (0,-156.0) rectangle (32,-132.0);
\path[fill=white] (32,-156.0) rectangle (64,-132.0);
\path[fill=blue!20!white] (64,-156.0) rectangle (96,-132.0);
\node[text=black] at (80.0,-144) {36};
\path[fill=white] (96,-156.0) rectangle (128,-132.0);
\path[fill=white] (128,-156.0) rectangle (160,-132.0);
\path[fill=green!65!white] (336,-153) rectangle (352.8,-135);
\path[fill=blue!65!white] (352.8,-153) rectangle (357.6,-135);
\path[fill=red!65!white] (357.6,-153) rectangle (364.8,-135);
\node[anchor=west,inner sep=2pt,font=\tiny] at (364.8,-144) {36};
\node[anchor=west,align=left,text width=144pt,inner sep=0pt,font=\bfseries\scriptsize] at (184,-168) {\em The Arithmetic of Elliptic Curves};
\path[fill=blue!20!white] (0,-180.0) rectangle (32,-156.0);
\node[text=black] at (16.0,-168) {1};
\path[fill=white] (32,-180.0) rectangle (64,-156.0);
\path[fill=white] (64,-180.0) rectangle (96,-156.0);
\path[fill=blue!20!white] (96,-180.0) rectangle (128,-156.0);
\node[text=black] at (112.0,-168) {5};
\path[fill=blue!20!white] (128,-180.0) rectangle (160,-156.0);
\node[text=black] at (144.0,-168) {25};
\path[fill=blue!65!white] (336.0,-177) rectangle (344.8,-159);
\path[fill=red!65!white] (344.8,-177) rectangle (360.8,-159);
\node[anchor=west,inner sep=2pt,font=\tiny] at (360.8,-168) {31};
\node[anchor=west,align=left,text width=144pt,inner sep=0pt,font=\bfseries\scriptsize] at (184,-192) {\em Iwasawa Theory for Elliptic Curves};
\path[fill=white] (0,-204.0) rectangle (32,-180.0);
\path[fill=white] (32,-204.0) rectangle (64,-180.0);
\path[fill=blue!20!white] (64,-204.0) rectangle (96,-180.0);
\node[text=black] at (80.0,-192) {6};
\path[fill=white] (96,-204.0) rectangle (128,-180.0);
\path[fill=blue!20!white] (128,-204.0) rectangle (160,-180.0);
\node[text=black] at (144.0,-192) {13};
\path[fill=green!65!white] (336,-201) rectangle (344.0,-183);
\path[fill=blue!65!white] (344.0,-201) rectangle (349.6,-183);
\path[fill=red!65!white] (349.6,-201) rectangle (351.20000000000005,-183);
\node[anchor=west,inner sep=2pt,font=\tiny] at (351.20000000000005,-192) {19};
\node[anchor=west,align=left,text width=144pt,inner sep=0pt,font=\bfseries\scriptsize] at (184,-216) {\em Primes of the Form $x^2+ny^2$};
\path[fill=blue!20!white] (0,-228.0) rectangle (32,-204.0);
\node[text=black] at (16.0,-216) {14};
\path[fill=white] (32,-228.0) rectangle (64,-204.0);
\path[fill=white] (64,-228.0) rectangle (96,-204.0);
\path[fill=blue!20!white] (96,-228.0) rectangle (128,-204.0);
\node[text=black] at (112.0,-216) {1};
\path[fill=white] (128,-228.0) rectangle (160,-204.0);
\path[fill=green!65!white] (336,-225) rectangle (336.8,-207);
\path[fill=blue!65!white] (336.8,-225) rectangle (343.2,-207);
\path[fill=red!65!white] (343.2,-225) rectangle (348.0,-207);
\node[anchor=west,inner sep=2pt,font=\tiny] at (348.0,-216) {15};
\node[anchor=west,align=left,text width=144pt,inner sep=0pt,font=\bfseries\scriptsize] at (184,-240) {\em Euler Systems};
\path[fill=white] (0,-252.0) rectangle (32,-228.0);
\path[fill=white] (32,-252.0) rectangle (64,-228.0);
\path[fill=white] (64,-252.0) rectangle (96,-228.0);
\path[fill=white] (96,-252.0) rectangle (128,-228.0);
\path[fill=blue!20!white] (128,-252.0) rectangle (160,-228.0);
\node[text=black] at (144.0,-240) {9};
\path[fill=blue!65!white] (336.0,-249) rectangle (340.8,-231);
\path[fill=red!65!white] (340.8,-249) rectangle (343.2,-231);
\node[anchor=west,inner sep=2pt,font=\tiny] at (343.2,-240) {9};
\node[anchor=west,align=left,text width=144pt,inner sep=0pt,font=\bfseries\scriptsize] at (184,-264) {\em Foundations of Analytic Number Theory};
\path[fill=white] (0,-276.0) rectangle (32,-252.0);
\path[fill=blue!20!white] (32,-276.0) rectangle (64,-252.0);
\node[text=black] at (48.0,-264) {8};
\path[fill=white] (64,-276.0) rectangle (96,-252.0);
\path[fill=white] (96,-276.0) rectangle (128,-252.0);
\path[fill=white] (128,-276.0) rectangle (160,-252.0);
\path[fill=blue!65!white] (336.0,-273) rectangle (336.8,-255);
\path[fill=red!65!white] (336.8,-273) rectangle (342.40000000000003,-255);
\node[anchor=west,inner sep=2pt,font=\tiny] at (342.40000000000003,-264) {8};
\draw[black!22,line width=0.3pt] (336,12) -- (336,-276);
\draw[black!22,line width=0.3pt] (0,12) -- (0,-276);
\draw[black!22,line width=0.3pt] (32,12) -- (32,-276);
\draw[black!22,line width=0.3pt] (64,12) -- (64,-276);
\draw[black!22,line width=0.3pt] (96,12) -- (96,-276);
\draw[black!22,line width=0.3pt] (128,12) -- (128,-276);
\draw[black!22,line width=0.3pt] (160,12) -- (160,-276);
\draw[black!22,line width=0.3pt] (0,12) -- (160,12);
\draw[black!22,line width=0.3pt] (0,-12) -- (160,-12);
\draw[black!22,line width=0.3pt] (0,-36) -- (160,-36);
\draw[black!22,line width=0.3pt] (0,-60) -- (160,-60);
\draw[black!22,line width=0.3pt] (0,-84) -- (160,-84);
\draw[black!22,line width=0.3pt] (0,-108) -- (160,-108);
\draw[black!22,line width=0.3pt] (0,-132) -- (160,-132);
\draw[black!22,line width=0.3pt] (0,-156) -- (160,-156);
\draw[black!22,line width=0.3pt] (0,-180) -- (160,-180);
\draw[black!22,line width=0.3pt] (0,-204) -- (160,-204);
\draw[black!22,line width=0.3pt] (0,-228) -- (160,-228);
\draw[black!22,line width=0.3pt] (0,-252) -- (160,-252);
\draw[black!22,line width=0.3pt] (0,-276) -- (160,-276);
\end{tikzpicture}

\caption{Source, subject, and retained difficulty distributions of the 474 problems. Rows share the same source titles. (a) Shaded cells give the number of problems in each source and subject area. Blank cells denote zero. Each problem has one primary area. (b) Stacked bars count easy, medium, and hard problems; end labels give source totals. The tiers are organizational labels, not empirically calibrated difficulty measurements. NT: number theory.}
\label{fig:sources}
\end{figure}
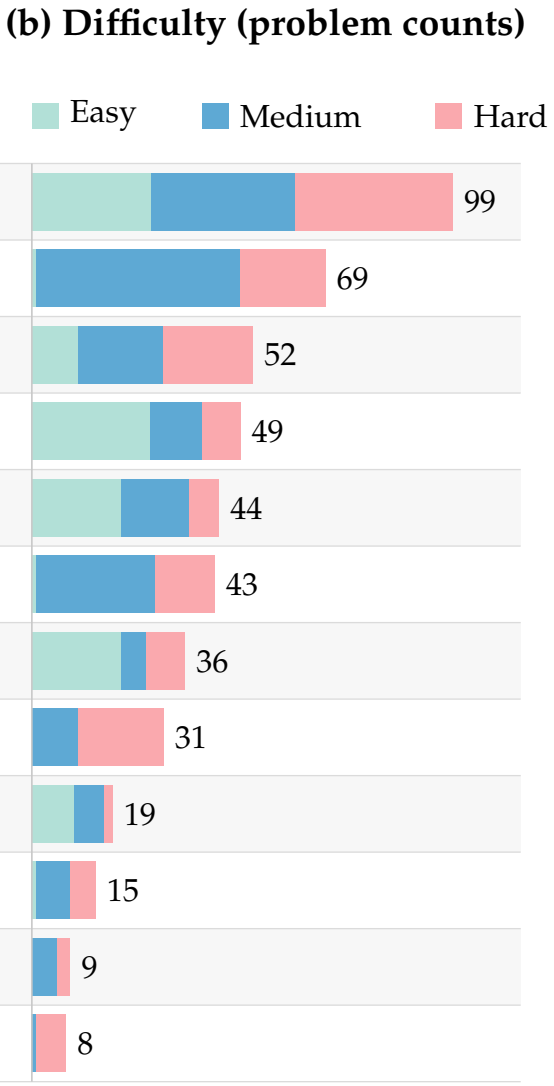

%% file: app/figure_solver_coverage.tex
\begin{figure}[tbp]
\centering
\begin{subfigure}[t]{.49\linewidth}
\centering
\begin{tikzpicture}[x=1pt,y=1pt,font=\tiny]
\draw[black!12] (0.0,9) -- (0.0,-67);
\draw[black!65,line width=.4pt] (0.0,-67) -- (0.0,-70);
\node[anchor=north,inner sep=2pt] at (0.0,-69) {0};
\draw[black!12] (25.0,9) -- (25.0,-67);
\draw[black!65,line width=.4pt] (25.0,-67) -- (25.0,-70);
\node[anchor=north,inner sep=2pt] at (25.0,-69) {100};
\draw[black!12] (50.0,9) -- (50.0,-67);
\draw[black!65,line width=.4pt] (50.0,-67) -- (50.0,-70);
\node[anchor=north,inner sep=2pt] at (50.0,-69) {200};
\draw[black!12] (75.0,9) -- (75.0,-67);
\draw[black!65,line width=.4pt] (75.0,-67) -- (75.0,-70);
\node[anchor=north,inner sep=2pt] at (75.0,-69) {300};
\draw[black!12] (100.0,9) -- (100.0,-67);
\draw[black!65,line width=.4pt] (100.0,-67) -- (100.0,-70);
\node[anchor=north,inner sep=2pt] at (100.0,-69) {400};
\draw[black!12] (118.5,9) -- (118.5,-67);
\draw[black!65,line width=.4pt] (118.5,-67) -- (118.5,-70);
\node[anchor=north,inner sep=2pt] at (118.5,-69) {474};
\node[anchor=east,inner sep=4pt] at (0,0) {GPT-6.1-Sol};
\path[fill=black!45] (0,-7) rectangle (109.5,7);
\node[anchor=west,inner sep=2pt] at (109.5,0) {438};
\node[anchor=east,inner sep=4pt] at (0,-18) {GPT-6-Luna};
\path[fill=black!45] (0,-25) rectangle (65.0,-11);
\node[anchor=west,inner sep=2pt] at (65.0,-18) {260};
\node[anchor=east,inner sep=4pt] at (0,-36) {Kimi K3.1 Pro};
\path[fill=black!45] (0,-43) rectangle (87.25,-29);
\node[anchor=west,inner sep=2pt] at (87.25,-36) {349};
\node[anchor=east,inner sep=4pt] at (0,-54) {DeepSeek V4.1 Flash};
\path[fill=black!45] (0,-61) rectangle (77.5,-47);
\node[anchor=west,inner sep=2pt] at (77.5,-54) {310};
\draw[black!65,line width=.4pt] (0,9) -- (0,-67) -- (122,-67);
\node at (59,-86) {Number of problems (out of 474)};
\node[anchor=east,inner sep=4pt] at (0,-109) {Overall overlap};
\path[fill=blue!65!white] (0,-117) rectangle (64.0,-101);
\node at (32.0,-109) {256};
\path[fill=green!65!white] (64.0,-117) rectangle (109.5,-101);
\node at (86.75,-109) {182};
\path[fill=red!65!white] (109.5,-117) rectangle (118.5,-101);
\node at (114.0,-109) {36};
\path[fill=blue!65!white] (0,-133) rectangle (5,-129);
\node[anchor=west,inner sep=2pt] at (5,-131) {All four};
\path[fill=green!65!white] (37,-133) rectangle (42,-129);
\node[anchor=west,inner sep=2pt] at (42,-131) {One to three};
\path[fill=red!65!white] (92,-133) rectangle (97,-129);
\node[anchor=west,inner sep=2pt] at (97,-131) {None};
\path[use as bounding box] (0,-138) rectangle (122,9);
\end{tikzpicture}
\caption{Whole-problem coverage}
\label{fig:solver-summary}
\end{subfigure}\hfill
\begin{subfigure}[t]{.49\linewidth}
\centering
\begin{tikzpicture}[x=1pt,y=1pt,font=\tiny]
\draw[black!12] (0.0,9) -- (0.0,-103);
\draw[black!65,line width=.4pt] (0.0,-103) -- (0.0,-106);
\node[anchor=north,inner sep=2pt] at (0.0,-105) {0};
\draw[black!12] (42.5,9) -- (42.5,-103);
\draw[black!65,line width=.4pt] (42.5,-103) -- (42.5,-106);
\node[anchor=north,inner sep=2pt] at (42.5,-105) {50};
\draw[black!12] (85.0,9) -- (85.0,-103);
\draw[black!65,line width=.4pt] (85.0,-103) -- (85.0,-106);
\node[anchor=north,inner sep=2pt] at (85.0,-105) {100};
\node[anchor=east,inner sep=4pt] at (0,0.0) {Classical arithmetic};
\path[fill=blue!65!white] (0,-8) rectangle (68,8);
\node at (34,0) {80};
\path[fill=green!65!white] (68,-8) rectangle (85,8);
\node at (76.5,0) {20};
\node[anchor=west,inner sep=2pt] at (85.0,0.0) {100};
\node[anchor=east,inner sep=4pt] at (0,-22.5) {Analytic NT};
\path[fill=blue!65!white] (0,-30.5) rectangle (34,-14.5);
\node at (17,-22.5) {40};
\path[fill=green!65!white] (34,-30.5) rectangle (61.2,-14.5);
\node at (47.6,-22.5) {32};
\path[fill=red!65!white] (61.2,-30.5) rectangle (62.05,-14.5);
\node[anchor=west,inner sep=2pt] at (62.05,-22.5) {73};
\node[anchor=east,inner sep=4pt] at (0,-45.0) {Algebraic foundations};
\path[fill=blue!65!white] (0,-53) rectangle (44.2,-37);
\node at (22.1,-45) {52};
\path[fill=green!65!white] (44.2,-53) rectangle (62.9,-37);
\node at (53.55,-45) {22};
\path[fill=red!65!white] (62.9,-53) rectangle (64.6,-37);
\node[anchor=west,inner sep=2pt] at (64.6,-45.0) {76};
\node[anchor=east,inner sep=4pt] at (0,-67.5) {Algebraic NT};
\path[fill=blue!65!white] (0,-75.5) rectangle (27.2,-59.5);
\node at (13.6,-67.5) {32};
\path[fill=green!65!white] (27.2,-75.5) rectangle (72.25,-59.5);
\node at (49.725,-67.5) {53};
\path[fill=red!65!white] (72.25,-75.5) rectangle (80.75,-59.5);
\node at (76.5,-67.5) {10};
\node[anchor=west,inner sep=2pt] at (80.75,-67.5) {95};
\node[anchor=east,inner sep=4pt] at (0,-90.0) {Arithmetic geometry};
\path[fill=blue!65!white] (0,-98) rectangle (44.2,-82);
\node at (22.1,-90) {52};
\path[fill=green!65!white] (44.2,-98) rectangle (90.95,-82);
\node at (67.575,-90) {55};
\path[fill=red!65!white] (90.95,-98) rectangle (110.5,-82);
\node at (100.725,-90) {23};
\node[anchor=west,inner sep=2pt] at (110.5,-90.0) {130};
\draw[black!65,line width=.4pt] (0,9) -- (0,-103) -- (115,-103);
\node at (55,-123) {Number of problems};
\path[use as bounding box] (0,-138) rectangle (115,9);
\end{tikzpicture}
\caption{Coverage overlap by area}
\label{fig:areas}
\end{subfigure}
\caption{Verified whole-problem coverage under the experimental two-hour cutoff rule.
(a) Gray bars show each system's solved count out of 474; the lower stacked bar partitions the corpus into problems solved by all four systems, one to three systems, and none.
(b) The same partition is shown by area; segment labels give counts where space permits, and end labels give area totals.
Both panels use the legend below the overall overlap bar in (a).
NT: number theory.}
\label{fig:solver-coverage}
\end{figure}
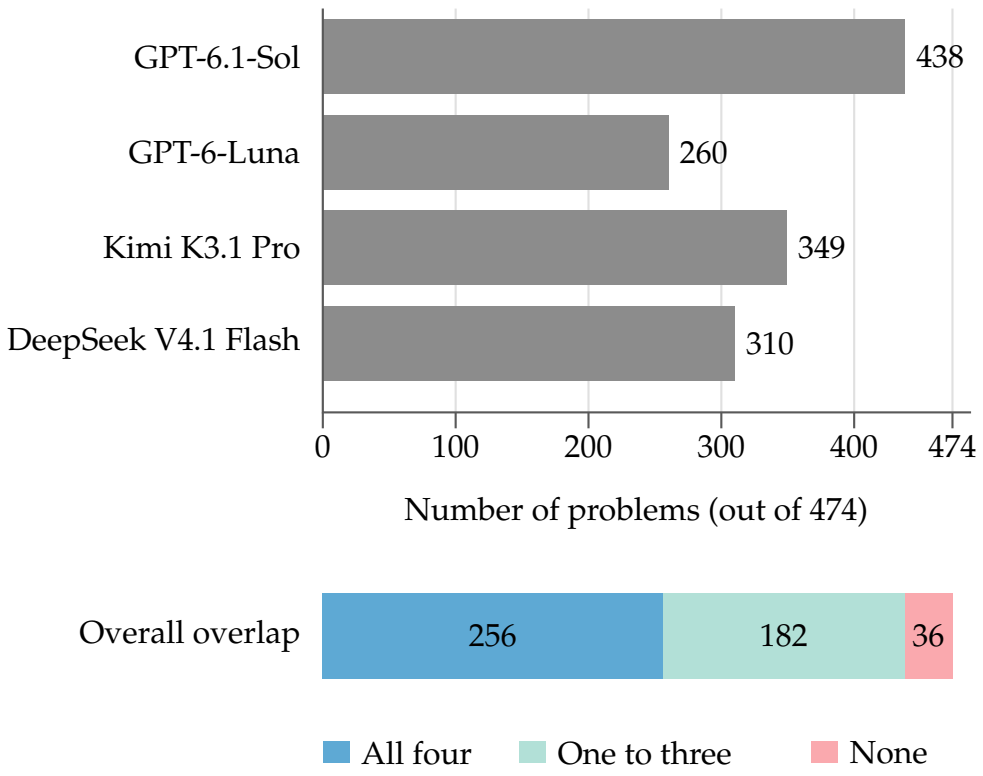
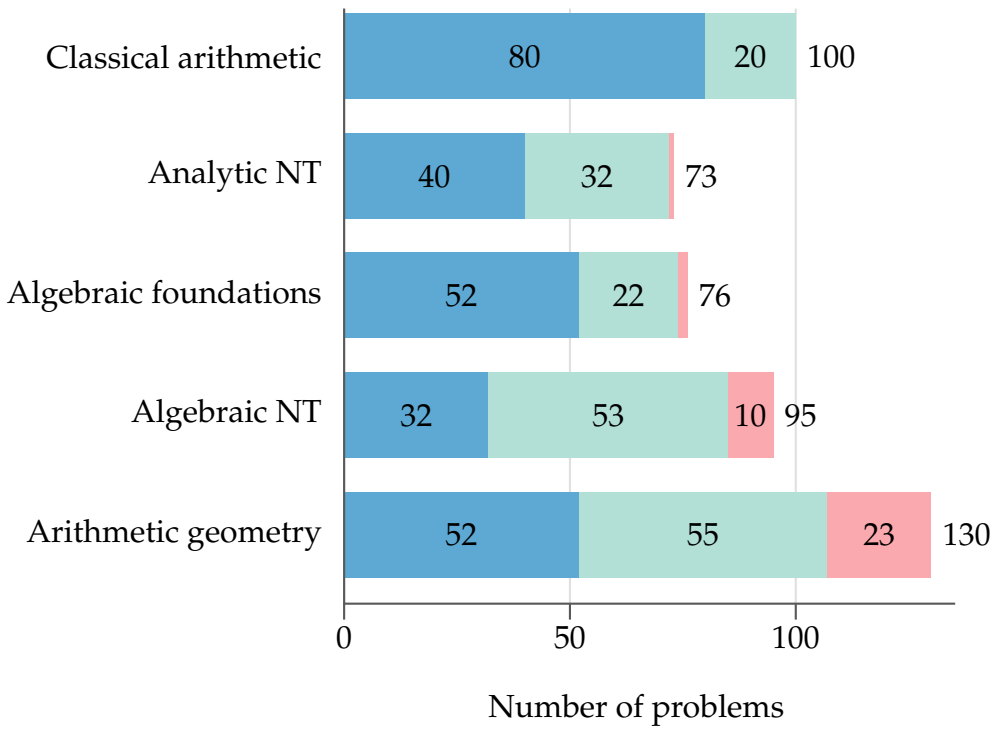

%% file: app/table_book_tiers.tex
\begin{table}[t]
\centering
\footnotesize
\caption{Problems, public proof targets, and difficulty tiers by source book. Books appear in the same order as in Figure~\ref{fig:sources}.}
\label{tab:book-tiers}
\begin{tabular*}{\linewidth}{@{\hspace{5pt}\extracolsep{\fill}} l r r r r r @{\hspace{5pt}}}
\toprule
Source book & Problems & Targets & Easy & Medium & Hard \\
\midrule
\emph{Algebraic Number Theory} & 99 & 133 & 28 & 34 & 37 \\
\emph{Introduction to Analytic Number Theory} & 69 & 99 & 1 & 48 & 20 \\
\emph{$p$-adic Hodge Theory} & 52 & 71 & 11 & 20 & 21 \\
\emph{Elementary Number Theory} & 49 & 71 & 28 & 12 & 9 \\
\emph{Problems in Algebraic Number Theory} & 44 & 61 & 21 & 16 & 7 \\
\emph{Rational Points on Elliptic Curves} & 43 & 84 & 1 & 28 & 14 \\
\emph{Introduction to Commutative Algebra} & 36 & 71 & 21 & 6 & 9 \\
\emph{The Arithmetic of Elliptic Curves} & 31 & 48 & 0 & 11 & 20 \\
\emph{Iwasawa Theory for Elliptic Curves} & 19 & 28 & 10 & 7 & 2 \\
\emph{Primes of the Form $x^2+ny^2$} & 15 & 17 & 1 & 8 & 6 \\
\emph{Euler Systems} & 9 & 9 & 0 & 6 & 3 \\
\emph{Foundations of Analytic Number Theory} & 8 & 15 & 0 & 1 & 7 \\
\midrule
Total & 474 & 707 & 122 & 197 & 155 \\
\bottomrule
\end{tabular*}
\end{table}

%% file: app/table_interfaces.tex
\begin{table}[t]
\centering
\footnotesize
\caption{Problems and public proof targets by interface label in the released benchmark. A problem can have more than one target.}
\label{tab:interfaces}
\begin{tabular*}{\linewidth}{@{\hspace{5pt}\extracolsep{\fill}} l r r @{\hspace{5pt}}}
\toprule
Interface & Problems & Public targets \\
\midrule
\code{none} & 454 & 685 \\
\code{concrete} & 5 & 7 \\
\code{conditional} & 15 & 15 \\
\midrule
Total & 474 & 707 \\
\bottomrule
\end{tabular*}
\end{table}

%% file: main.bbl
\begin{thebibliography}{19}
\providecommand{\natexlab}[1]{#1}
\providecommand{\url}[1]{\texttt{#1}}
\expandafter\ifx\csname urlstyle\endcsname\relax
  \providecommand{\doi}[1]{doi: #1}\else
  \providecommand{\doi}{doi: \begingroup \urlstyle{rm}\Url}\fi

\bibitem[Arnal et~al.(2026)Arnal, Rammal, Patel, Gloeckle, Piotrowski, Hayat, Kempe, Munos, and Cabannes]{arnal2026autoformbench}
Charles Arnal, Ahmad Rammal, Niket Patel, Fabian Gloeckle, Bartosz Piotrowski, Amaury Hayat, Julia Kempe, R{\'e}mi Munos, and Vivien Cabannes.
\newblock {AutoformBench}: A lean formalization benchmark for advanced mathematics.
\newblock \emph{arXiv preprint arXiv:2611.33165}, 2026.
\newblock URL \url{https://arxiv.org/abs/2611.33165v1}.

\bibitem[Azerbayev et~al.(2023)Azerbayev, Piotrowski, Schoelkopf, Ayers, Radev, and Avigad]{azerbayev2023proofnet}
Zhangir Azerbayev, Bartosz Piotrowski, Hailey Schoelkopf, Edward~W. Ayers, Dragomir Radev, and Jeremy Avigad.
\newblock {ProofNet}: Autoformalizing and formally proving undergraduate-level mathematics.
\newblock \emph{arXiv preprint arXiv:2302.12433}, 2023.
\newblock URL \url{https://arxiv.org/abs/2302.12433}.

\bibitem[Brinon and Conrad(2009)]{brinonconrad2009}
Olivier Brinon and Brian Conrad.
\newblock {CMI} summer school notes on $p$-adic hodge theory, 2009.
\newblock URL \url{https://math.stanford.edu/~conrad/papers/notes.pdf}.

\bibitem[de~Moura and Ullrich(2021)]{demoura2021lean}
Leonardo de~Moura and Sebastian Ullrich.
\newblock The {Lean} 4 theorem prover and programming language.
\newblock In \emph{Automated Deduction -- CADE 28}, pp.\  625--635. Springer, 2021.
\newblock \doi{10.1007/978-3-030-79876-5_37}.

\bibitem[Gehrunger et~al.(2026)Gehrunger, Dekoninck, and Vechev]{gehrunger2026arxivlean}
Tim Gehrunger, Jasper Dekoninck, and Martin Vechev.
\newblock {ArXivLean}: How well can {LLMs} formally prove research math?, 2026.
\newblock URL \url{https://matharena.ai/arxivlean/}.
\newblock Initial release, April 21, 2026; March 2026 cohort.

\bibitem[Greenberg(1998)]{greenberg1998}
Ralph Greenberg.
\newblock Iwasawa theory for elliptic curves.
\newblock \emph{arXiv preprint math/9809206}, 1998.
\newblock URL \url{https://arxiv.org/abs/math/9809206}.

\bibitem[Hu et~al.(2024)Hu, Zhu, and Welleck]{hu2024minictx}
Jiewen Hu, Thomas Zhu, and Sean Welleck.
\newblock {miniCTX}: Neural theorem proving with (long-)contexts.
\newblock \emph{arXiv preprint arXiv:2408.03350}, 2024.
\newblock URL \url{https://arxiv.org/abs/2408.03350v1}.

\bibitem[Jiang et~al.(2025)Jiang, He, Wang, Gao, Hu, Wang, Guan, Wu, Dai, Xiao, and Dong]{jiang2025fate}
Jiedong Jiang, Wanyi He, Yuefeng Wang, Guoxiong Gao, Yongle Hu, Jingting Wang, Nailing Guan, Peihao Wu, Chunbo Dai, Liang Xiao, and Bin Dong.
\newblock {FATE}: A formal benchmark series for frontier algebra of multiple difficulty levels.
\newblock \emph{arXiv preprint arXiv:2511.02872}, 2025.
\newblock URL \url{https://arxiv.org/abs/2511.02872v1}.

\bibitem[Liu et~al.(2025)Liu, Lin, Bayer, Dillies, Jiang, Liang, Soletskyi, Wang, Xie, Xiong, Yang, Zhang, Zhi, Li, and Liu]{liu2025combibench}
Junqi Liu, Xiaohan Lin, Jonas Bayer, Yael Dillies, Weijie Jiang, Xiaodan Liang, Roman Soletskyi, Haiming Wang, Yunzhou Xie, Beibei Xiong, Zhengfeng Yang, Jujian Zhang, Lihong Zhi, Jia Li, and Zhengying Liu.
\newblock {CombiBench}: Benchmarking {LLM} capability for combinatorial mathematics.
\newblock \emph{arXiv preprint arXiv:2505.03171}, 2025.
\newblock URL \url{https://arxiv.org/abs/2505.03171v1}.

\bibitem[Long et~al.(2026)Long, Zhang, Li, Zhou, Sun, and Wen]{long2026cambench}
Wentao Long, Yunfei Zhang, Chenyi Li, Li~Zhou, Chumin Sun, and Zaiwen Wen.
\newblock {CAM-Bench}: A benchmark for computational and applied mathematics in {Lean}.
\newblock \emph{arXiv preprint arXiv:2605.17255}, 2026.
\newblock URL \url{https://arxiv.org/abs/2605.17255v1}.

\bibitem[Ravi et~al.(2026)Ravi, Ying, Nesterov, Krishnan, Uskuplu, Xia, Aswedige, and Nashold]{ravi2026formalproofbench}
Nikil Ravi, Kexing Ying, Vasilii Nesterov, Rayan Krishnan, Elif Uskuplu, Bingyu Xia, Janitha Aswedige, and Langston Nashold.
\newblock {FormalProofBench}: Can models write graduate level math proofs that are formally verified?
\newblock \emph{arXiv preprint arXiv:2603.26996}, 2026.
\newblock URL \url{https://arxiv.org/abs/2603.26996v1}.

\bibitem[Ren et~al.(2025)Ren, Shao, Song, et~al.]{ren2025prover}
Z.~Z. Ren, Zhihong Shao, Junxiao Song, et~al.
\newblock {DeepSeek-Prover-V2}: Advancing formal mathematical reasoning via reinforcement learning for subgoal decomposition.
\newblock \emph{arXiv preprint arXiv:2504.21801}, 2025.
\newblock URL \url{https://arxiv.org/abs/2504.21801}.

\bibitem[Rubin(2000)]{rubin2000}
Karl Rubin.
\newblock \emph{Euler Systems}.
\newblock Princeton University Press, 2000.
\newblock URL \url{https://press.princeton.edu/books/paperback/9780691050768/euler-systems}.

\bibitem[{The mathlib Community}(2020)]{mathlib2020}
{The mathlib Community}.
\newblock The {Lean} mathematical library.
\newblock In \emph{Proceedings of the 9th ACM SIGPLAN International Conference on Certified Programs and Proofs}, pp.\  367--381, 2020.
\newblock \doi{10.1145/3372885.3373824}.
\newblock URL \url{https://arxiv.org/abs/1910.09336}.

\bibitem[Tsoukalas et~al.(2024)Tsoukalas, Lee, Jennings, Xin, Ding, Jennings, Thakur, and Chaudhuri]{tsoukalas2024putnam}
George Tsoukalas, Jasper Lee, John Jennings, Jimmy Xin, Michelle Ding, Michael Jennings, Amitayush Thakur, and Swarat Chaudhuri.
\newblock {PutnamBench}: Evaluating neural theorem-provers on the putnam mathematical competition.
\newblock \emph{arXiv preprint arXiv:2407.11214}, 2024.
\newblock URL \url{https://arxiv.org/abs/2407.11214v2}.

\bibitem[Yang et~al.(2023)Yang, Swope, Gu, Chalamala, Song, Yu, Godil, Prenger, and Anandkumar]{yang2023leandojo}
Kaiyu Yang, Aidan~M. Swope, Alex Gu, Rahul Chalamala, Peiyang Song, Shixing Yu, Saad Godil, Ryan Prenger, and Anima Anandkumar.
\newblock {LeanDojo}: Theorem proving with retrieval-augmented language models.
\newblock In \emph{Advances in Neural Information Processing Systems}, volume~36, 2023.
\newblock URL \url{https://arxiv.org/abs/2306.15626}.

\bibitem[Yu et~al.(2025)Yu, Peng, Ding, Li, Peng, Liu, Zhang, Yuan, Xin, Huang, Wen, Zhang, and Liu]{yu2025formalmath}
Zhouliang Yu, Ruotian Peng, Keyi Ding, Yizhe Li, Zhongyuan Peng, Minghao Liu, Yifan Zhang, Zheng Yuan, Huajian Xin, Wenhao Huang, Yandong Wen, Ge~Zhang, and Weiyang Liu.
\newblock {FormalMATH}: Benchmarking formal mathematical reasoning of large language models.
\newblock \emph{arXiv preprint arXiv:2505.02735}, 2025.
\newblock URL \url{https://arxiv.org/abs/2505.02735v1}.

\bibitem[Zheng et~al.(2022)Zheng, Han, and Polu]{zheng2022minif2f}
Kunhao Zheng, Jesse~Michael Han, and Stanislas Polu.
\newblock {MiniF2F}: A cross-system benchmark for formal olympiad-level mathematics.
\newblock In \emph{International Conference on Learning Representations}, 2022.
\newblock URL \url{https://arxiv.org/abs/2109.00110}.

\bibitem[Zheng et~al.(2026)]{zheng2026reuf2f}
Zeyu Zheng et~al.
\newblock {ReuF2F}: Benchmarking coding agents on formalized undergraduate research problems.
\newblock \emph{arXiv preprint arXiv:2610.27046}, 2026.
\newblock URL \url{https://arxiv.org/abs/2610.27046v1}.

\end{thebibliography}
